\pdfoutput=1
\documentclass{article}
\usepackage[preprint]{neurips_2026}
\setcitestyle{authoryear,round,semicolon}
\usepackage[utf8]{inputenc}
\usepackage[T1]{fontenc}
\usepackage{amsmath,amssymb}
\usepackage{microtype}
\usepackage{xcolor}
\usepackage{url}
\usepackage[colorlinks=true,linkcolor=black,citecolor=black,urlcolor=blue!45!black]{hyperref}
\usepackage{longtable,booktabs,array}
\usepackage{calc}
\usepackage{etoolbox}
\makeatletter
\patchcmd\longtable{\par}{\if@noskipsec\mbox{}\fi\par}{}{}
\makeatother
\IfFileExists{footnotehyper.sty}{\usepackage{footnotehyper}}{\usepackage{footnote}}
\makesavenoteenv{longtable}
\usepackage{graphicx}
\makeatletter
\newsavebox\pandoc@box
\newcommand*\pandocbounded[1]{
  \sbox\pandoc@box{#1}%
  \Gscale@div\@tempa{\textheight}{\dimexpr\ht\pandoc@box+\dp\pandoc@box\relax}%
  \Gscale@div\@tempb{\linewidth}{\wd\pandoc@box}%
  \ifdim\@tempb\p@<\@tempa\p@\let\@tempa\@tempb\fi
  \ifdim\@tempa\p@<\p@\scalebox{\@tempa}{\usebox\pandoc@box}%
  \else\usebox{\pandoc@box}%
  \fi%
}
\def\fps@figure{tbp}
\makeatother

\usepackage{caption}
\AtBeginEnvironment{longtable}{\small}
\makeatletter
\AtBeginEnvironment{longtable}{%
  \protected\def\LT@tabularcr{%
    \relax\ifnum0=`}\fi
    \@ifstar
      {\def\crcr{\LT@crcr\noalign{\nobreak}}\let\cr\crcr\LT@t@bularcr}%
      {\def\crcr{\LT@crcr\noalign{\nobreak}}\let\cr\crcr\LT@t@bularcr}}}
\makeatother

\title{Instruction Distillation for Startup Pitch Ranking: LLMs as a
Scalable First-Pass Filter}
\author{%
  Mikhail L. Arbuzov\\
  Independent researcher
  \And
  Lee Mosbacker\\
  Independent researcher
}

\begin{document}
\maketitle

\begin{abstract}
Expert committees are the bottleneck of early-stage venture screening,
and a large language model (LLM) can relieve them as a first-pass filter
only if it judges pitches as the committee does. Nobody can tell it how.
Even where a rubric is written down, experts judge by criteria and
scales of their own, which they hold implicitly. We show that an LLM can
distill these implicit criteria and scales from the committee's raw
reviews, and that a small sample is enough. The LLM reads the reviews
beside the pitches they judge and writes down the criteria the reviews
share and what each score means, with no expert asked to state either;
we call this \emph{instruction distillation}. At one venture fund, an
LLM distilled the reviews of just thirty-five one-minute pitches into
four criteria on a single page. Two LLMs instructed with that page
ranked the same pitches in line with the committee: their agreement at
the top of the list scored 0.92 out of 1, where a random order scores
0.63. The fund then put the page into production, where an LLM reading
pitches ahead of the experts held back nearly half of the 110 it read. A
filter this simple costs a few cents per pitch, and with it the same
experts can screen almost twice as many startups.
\end{abstract}

\section{1. Introduction}\label{introduction}

A committee of experts can read only so much. In early-stage venture
screening, that limit decides how many startups a fund can consider. At
the venture fund we study, every applicant records a one-minute pitch,
at least ten experts review each pitch, and four pitches in five go no
further. Most of the committee's reading therefore goes to pitches that
stop there, so the fund can consider more startups only by finding more
expert hours. The committee is the bottleneck.

The obvious relief is to let a large language model (LLM) read first. As
a first-pass filter, it would score every pitch and pass only some of
them on to the experts. That helps only if the LLM judges pitches as the
committee does. The natural way to make it do so is to give it the
committee's criteria. But the experts cannot hand their criteria over,
because they hold them implicitly. At this fund each expert scores by
criteria of their own, with their own sense of what a 3 or a 4 means,
and sees nobody else's scores. Nor would a written rubric settle the
matter. Investors who judged a startup competition from one common
rubric agreed only weakly with one another \citep{csaszar2024artificial}. In
\citeauthor{clark2008impact}'s (\citeyear{clark2008impact}) study, the better business angels rated a pitch's
presentation, the more they wanted to pursue the investment, yet the
reasons they gave named the company, the market and the product. We read
the two findings together: even with a rubric, experts judge by criteria
and scales of their own, and the reasons they give leave out part of
what moves them. So nobody can tell the LLM how the committee judges,
the experts included.

What the committee does have is its reviews: each expert who scores a
pitch also writes a review for the founders. \emph{Instruction
distillation}, the method of this paper, has an LLM read those reviews
beside the pitches they judge and write down the criteria the reviews
share and what each score means. No expert is asked to state either. At
the fund, the reviews of just thirty-five pitches were enough: an LLM
distilled them into one page that comes down to four criteria and a
rating scale from 1 to 5.

The closest earlier study had a rubric to hand over. In the competition
cited above, \citet{csaszar2024artificial} gave an LLM the judges' own rubric
and found that its scores agreed with the judges' average more closely
than the judges agreed with one another. They propose the use we report:
an LLM that screens the first round, with comments the founders can use.
We take the case of a committee that has no rubric to hand over, and
recover its criteria and scale from its own reviews.

Reviews, too, are what experts say, so we did not take the page on
trust: we tested it against the committee's own ranking of the same
pitches. Both the scale and the criteria were distilled, and both were
at work in the test. Every way we instructed the two LLMs carried the
distilled scale. With the scale alone, they already ranked the pitches
in line with the committee; applying the four criteria one at a time put
them ahead of every other way at the top of the list. There, their
alignment with the committee reached 0.92, on a score on which a random
order averages 0.63 and a perfect match reaches 1. Everything the LLMs
were told about how this committee judges came out of the distillation.

The fund then put the page to work. In its production, an LLM instructed
with the page read 110 pitches ahead of the experts and held back 51 of
them (Figure 1). Experts who read only what such a filter passes are
spared nearly half of their reading, so the same experts can cover
almost twice as many startups, for a few cents a pitch. A committee that
keeps its reviews can do the same and check the result as we did, by
having the LLM rank cases the committee has already ranked.

\begin{figure}
\centering
\includegraphics[width=1\linewidth,height=\textheight,keepaspectratio,alt={The fund's screening funnel, with the LLM first-pass filter as a new first stage in front of the expert committee. An LLM distills the filter's one page of instructions from the committee's past reviews. In production the filter held back 51 of the 110 pitches it read.}]{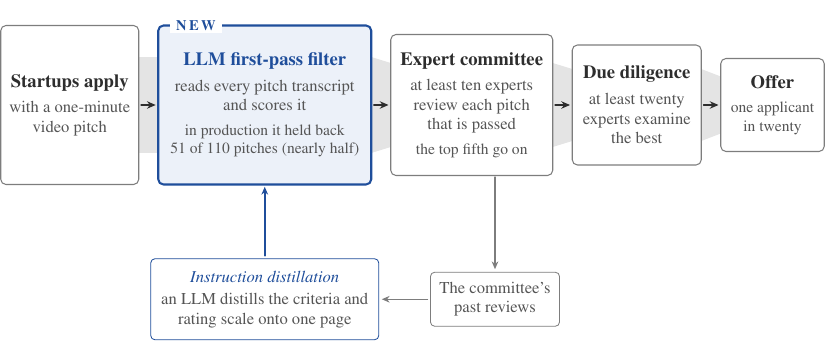}
\caption{The fund's screening funnel, with the LLM first-pass filter as
a new first stage in front of the expert committee. An LLM distills the
filter's one page of instructions from the committee's past reviews. In
production the filter held back 51 of the 110 pitches it read.}
\end{figure}

\section{2. Related work}\label{related-work}

Two lines of earlier work meet in this paper. LLMs have already ranked
startup material in line with investors, with a rubric and without one,
and criteria have been written down from human judgments before. Missing
from both is the committee whose criteria and scales are implicit. For
such a committee we recover the criteria from its own reviews, instruct
an LLM with them, set the LLM's ranking against the committee's, and
report the LLM at work as a first-pass filter.

LLMs have been set against investors under three kinds of instruction.
With the judges' own rubric, an LLM scored the business plans of a
startup competition on the rubric's ten categories, and its scores
correlated with the judges' average \citep{csaszar2024artificial}. With a
published rubric, an LLM graded transcripts of televised pitches much as
trained human graders did, and its grades predicted whether the show's
investors made a deal \citep{katcharovski2025predicting}. With no criteria
at all, LLMs chose which of two business models was more likely to
succeed, and many such choices, aggregated, gave a ranking that
correlated with that of a competition's expert judges \citep{doshi2025generative}. In each study the criteria either existed in writing before the
LLM arrived or were not used.

Writing criteria down from judgments is older than LLMs. Research on
judgment has long fitted a model of the judge to the judge's own past
decisions and used it in the judge's place \citep{dawes1979robust}; such a model
combines cues that someone has already named and coded. LLMs have since
written the criteria themselves, in words: from examples that experts
had labeled \citep{liu2024calibrating} and, closest to our method, from
reviewers' comments on documents \citep{yoshida2026feedback}. Yoshida et
al.~start where we start, from criteria that are tacit and hard to
elicit. But they use the recovered rubric to reproduce the reviewers'
comments on new documents; they neither rank with it nor set it against
a committee's ranking.

\emph{Instruction distillation} already names another technique, in the
literature on ranking for search: it transfers what a ranking model does
under costly, complex instructions to a cheaper way of prompting it \citep{sun2023instruction}. We use the term for distilling the instructions
themselves from what experts have written.

The filter changes the fund's decision system rather than its judges: it
adds a first stage in front of the committee (Figure 1). Decision System
Engineering models such a system as stages of judges, each of whose
scores combines the quality of what is judged, preferences the judges
share and chance, and it computes what the system selects \citep{arbuzov2026decision}. It has been applied to peer review. At ICLR, where the number of
reviewed papers grew eightfold from 2023 to 2027, first-round ratings
came to tell papers apart less well \citep{arbuzov2026iclr}; a
funnel that screens every submission automatically and saves full
expert reading for the finalists would need a little over half of
today's expert hours \citep{arbuzov2026funnel}. Our filter is
such a first stage, built for a venture committee and checked against
it.

\section{3. The setting}\label{the-setting}

The study sits inside one fund's screening process (Figure 1). The
committee is where the experts' reading goes, a first-pass filter would
stand in front of it and decide only which pitches it reads, and the
committee's own ranking is what we measure an LLM against.

Scouts find startups and invite them to apply. Each applicant records a
one-minute video pitch, which goes to at least ten experts from a pool
of more than fifty. Each expert scores the pitch from 1 to 5 without
seeing the others' scores and writes a review of it for the founders.
The top fifth of the pitches go on to due diligence, in which at least
twenty experts examine five more videos from each startup, and one
applicant in twenty receives an offer. The process is unpublished, and
we do not name the fund.

A first-pass filter is a new first stage, in front of the committee. The
LLM in it is one more fallible evaluator, one that decides only which
pitches the experts read. It scores every pitch and passes on to the
committee only those above a line. The committee judges them as it
judges every pitch today, and its ranking still decides which startups
reach due diligence. Both human stages stay behind the filter.

Each human stage passes on a fixed share from the top, so what matters
about a set of pitches is their order. The mean of a pitch's expert
scores is its \emph{committee score}, and the pitches in order of
committee score are \emph{the committee's ranking}. A filter in front of
the committee should order pitches as the committee would.
\emph{Alignment with the committee} is our name for how closely an LLM's
ranking follows the committee's.

The data are thirty-five pitches that the committee had already scored,
drawn at random. They span sectors, among them fintech, healthcare,
enterprise software and consumer technology. The startups were raising
their first funding round, and their committee scores run from 1.3 to
4.5.

\section{4. Instruction distillation}\label{instruction-distillation}

The method needs only what a committee already has: its pitches and the
reviews its experts wrote about them. An LLM works through this material
in three steps; for this fund, the result was one page that comes down
to four criteria and a rating scale.

First, for each pitch, the LLM reads the transcript together with the
experts' reviews of it and writes a report of what the reviewers marked
as good and as bad. Second, it draws ten samples of ten such reports
each, and from each sample it names the criteria that move the reviewers
most and the scale they score on. Third, it reads the ten resulting
analyses together and settles the criteria and their scale in one
document. Nothing else goes in. The method takes no expert's time,
because nobody is interviewed and nobody drafts a rubric, and it needs
no new material, because the experts write the reviews anyway, for the
founders. We ran the three steps on the reviews of the thirty-five
pitches of the sample. We did not keep the instructions the LLM was
given at each step, so a committee that runs the method writes its own,
and the test of Section 5 tells it whether they work.

The document that came out is the page. What the reviews share comes
down to four criteria and a rating scale that says what each score from
1 to 5 means. The four criteria concern the market, the solution, the
team and early traction. None of them will surprise an investor; the
distillation tells which four move this committee's reviewers most, and
what their scores mean. The page is the fund's document and is not
reproduced here. The fund later issued it as its guidelines for founders
and reviewers, after the pitches of the sample had been scored, so the
experts whose scores we use never saw it.

Four criteria drawn from thirty-five pitches are not much to go on. If
so little captures how the committee judges, an LLM instructed with it
should rank pitches as the committee does. That can be tested.

\section{5. The test}\label{the-test}

A committee can check a distilled page on cases it has already ranked.
An LLM ranks the same cases, and a score says how closely its ranking
follows the committee's, most of all at the top of the list, which holds
the cases the committee sends on. We ran this check on the thirty-five
pitches of the sample, which are also the pitches the page was distilled
from. Two LLMs ranked them under four ways of instructing them, all four
with the distilled rating scale and two with the distilled criteria as
well.

We call a way of instructing an LLM a \emph{setup}. Every setup gives
the LLM the role of a venture scout, the transcript of one pitch and the
page's rating scale, slightly shortened. Two setups add the whole page
and its four criteria. The \emph{one-at-a-time} setup calls the LLM four
times for each pitch, once per criterion, to reason about that criterion
alone and score it; the pitch's score is the mean of the four. The
\emph{all-at-once} setup has the LLM weigh the four criteria in a single
call and give one overall score. The other two setups go without the
criteria and keep only the rating scale. The \emph{minimal} setup asks
for one overall score, and the \emph{reasoning} setup asks the LLM to
reason step by step through the pitch's strengths and weaknesses before
it scores.

The rest of the design was the same for every setup. Each setup ran
twice on each of two models, Anthropic's Claude 3.7 Sonnet and OpenAI's
GPT-4.5 (preview), in April 2025. Both ran at a low temperature (about
0.2), a setting that makes an LLM's answers vary little from one call to
the next. One model's scoring of the thirty-five pitches under one setup
is a \emph{run}, which makes sixteen runs.

One difference between the LLMs and the committee could not be removed.
The committee watched a video; the LLM read only its transcript.
Alignment in this test therefore means that an LLM reading the words
alone arrives near the order the committee reached by watching.

We score alignment with normalized discounted cumulative gain (NDCG), a
standard measure for rankings that gives most weight to the top of a
list. The committee's ranking is sorted into four grades of eight or
nine pitches each. An LLM's list then earns, for each of its first ten
places, the grade of the pitch it put there, with less credit the lower
the place, and the total is divided by the most that any order could
earn. An alignment score of 1 means that the LLM filled its top ten as
the committee's grades would. Pitches that an LLM scored alike share the
credit of the places they occupy. We report the alignment score at the
top ten and at the top twenty. Even a random order earns some credit, so
every alignment score below is read beside what a random order scores.
At the top ten a random order averages 0.63 and exceeds 0.78 only one
time in twenty; at the top twenty the two figures are 0.71 and 0.81.

\section{6. Results: alignment with the
committee}\label{results-alignment-with-the-committee}

Instructed with the page, the LLMs ranked the pitches in line with the
committee, most closely when they applied the criteria one at a time.
That setup's lead over the other three is at the top of the list, where
losing a pitch costs most. The comparison of setups showed three things
besides: giving the criteria all at once did not help, the distilled
scale alone already ranked well, and averaging runs helped.

Figure 2 shows all sixteen runs at the top ten, beside what a random
order scores. With the criteria applied one at a time, three of the four
runs scored between 0.88 and 0.91, and the fourth, GPT-4.5's first run,
scored 0.78. Averaged, the four runs scored 0.92 at the top ten and 0.90
at the top twenty. To average runs, we take each pitch's mean score
across them and rank the pitches again by that mean. The averaged scores
are finer than any one run's and leave fewer ties, so an averaged
ranking can align more closely than each of the runs it averages, as it
does here. We call this average of the four one-at-a-time runs, two from
each model, the \emph{criteria ranking}; Section 7 uses it as a filter.

No other setup came as close at the top of the list. With four runs
averaged, the one-at-a-time setup stood at 0.92, against 0.88, 0.87 and
0.85 for the other three, and each model's best single run was a
one-at-a-time run. The lead did not hold in every run: in GPT-4.5's
first run the minimal setup was ahead (0.82 against 0.78). And it is a
lead at the top ten only. At the top twenty, the one-at-a-time setup and
the two setups without the criteria all stood at 0.90.

\begin{figure}
\centering
\includegraphics[width=1\linewidth,height=\textheight,keepaspectratio,alt={Alignment with the committee at the top ten, for each of the sixteen runs and for each setup's four runs averaged (each pitch's scores averaged across the four runs, and the pitches ranked again). The criteria applied one at a time come closest. Every averaged ranking lies above the range in which a random order lands nineteen times in twenty (grey band). The two setups labeled ``no criteria'' still carry the page's rating scale.}]{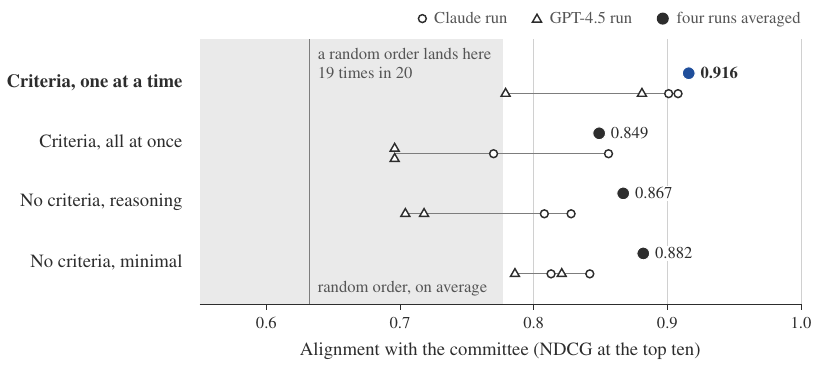}
\caption{Alignment with the committee at the top ten, for each of the
sixteen runs and for each setup's four runs averaged (each pitch's
scores averaged across the four runs, and the pitches ranked again). The
criteria applied one at a time come closest. Every averaged ranking lies
above the range in which a random order lands nineteen times in twenty
(grey band). The two setups labeled ``no criteria'' still carry the
page's rating scale.}
\end{figure}

The LLMs' scores for the pitches show where the lead came from. Asked
for one overall score, each model settled on a favorite number. In its
first run under each of the three setups that ask for one, Claude gave a
3 to about half the pitches, and GPT-4.5 gave a 4 to between 63\% and
77\% of them. Pitches that share a score are pitches the LLM has not
ranked. Bunched whole-number scores are known from the evaluation of
text \citep{liu2023geval}. Scoring the four criteria separately and
averaging the four scores broke the bunches up. Claude then used ten
distinct scores and GPT-4.5 nine, against three to five under a single
overall score, and the most common score went to about a third of the
pitches at most. The lead therefore belongs to the criteria and the
separate calls together; the test does not tell the two apart.

Given all at once, the criteria did not help. Averaged over its four
runs, the all-at-once setup had the lowest alignment of the four, at the
top ten and at the top twenty, below both setups without the criteria.
The LLM had the same page and the same four criteria, but it had to
weigh the four together and answer with one number. Its scores bunched
as much as they did without the criteria. We read this as a limit of the
models of that date, which could not do several things in one pass and
needed the criteria one at a time.

With the distilled scale alone, the LLMs already ranked well. All eight
runs of the two setups without the criteria scored above the random
average, and six of them above 0.78. Averaged over four runs, the two
setups reached 0.87 and 0.88 at the top ten. In this test the criteria
applied one at a time added the lead at the top of the list.

Averaging the runs helped. In three of the four setups the four runs
averaged aligned with the committee more closely than any single run,
and in the fourth they came within 0.01 of the best one. Aggregating an
LLM's judgments has the same effect elsewhere \citep{doshi2025generative}.
Averaging all sixteen runs, the four setups weighted equally, gives what
we call the \emph{pooled ranking}. It scored 0.90 at the top ten, just
behind the criteria ranking, and 0.92 at the top twenty, the closest of
all the rankings we report at that depth.

\section{7. Results: the first-pass
filter}\label{results-the-first-pass-filter}

An alignment score says how close two rankings are, but a fund wants to
know what a filter would let through and what it would hold back. On the
study's pitches, a shortlist of twenty keeps most of the committee's
strongest pitches, and about one more of them when all the runs are
pooled. In the fund's production the filter held back nearly half of
what it read, which is reading taken off the experts, and running it
costs next to nothing beside that reading.

For the study's pitches we set the shortlist at twenty of the
thirty-five, a little over half; a fund would choose its own cut-off.
Figure 3 shows what the criteria ranking then lets through, and Table 1
sets the counts beside what a shortlist of twenty drawn at random would
keep. The pitches that matter most are the committee's top seven, the
fifth that it sends on to due diligence. A random shortlist would keep
four of them. The criteria ranking keeps five or six, depending on which
two of the three pitches tied for the committee's sixth to eighth places
are counted in its top seven, and the pooled ranking keeps six or seven.
On every row of the table the pooled ranking keeps about one pitch more
than the criteria ranking, which is what pooling all the runs added. At
the bottom of the list the committee and the criteria ranking agree
outright: the four pitches the committee scored lowest are the four with
the lowest LLM scores.

\begin{figure}
\centering
\includegraphics[width=1\linewidth,height=\textheight,keepaspectratio,alt={Each of the thirty-five pitches by its committee score and its LLM score under the criteria ranking. The LLM's shortlist of twenty is the pitches above the horizontal line and one of the two on it. The shortlist holds four of the committee's five clear leaders and two of the three pitches tied for its sixth to eighth places, so five or six of the committee's top seven.}]{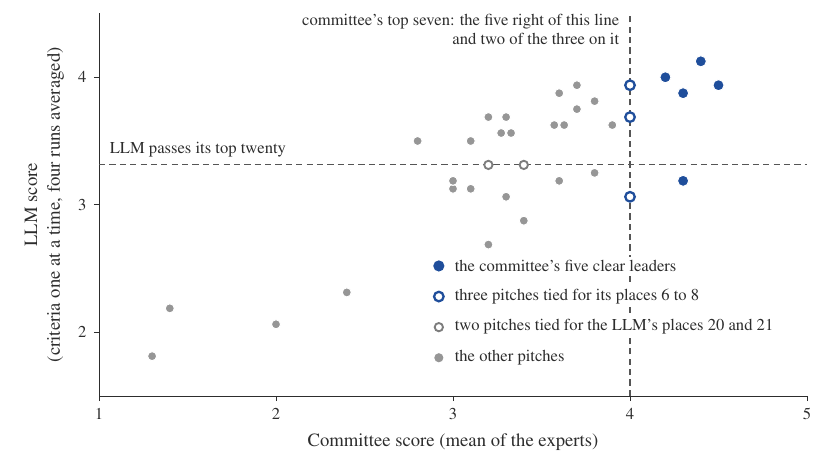}
\caption{Each of the thirty-five pitches by its committee score and its
LLM score under the criteria ranking. The LLM's shortlist of twenty is
the pitches above the horizontal line and one of the two on it. The
shortlist holds four of the committee's five clear leaders and two of
the three pitches tied for its sixth to eighth places, so five or six of
the committee's top seven.}
\end{figure}

\begin{longtable}[]{@{}llll@{}}
\caption{How many of the committee's highest-ranked pitches a shortlist
of twenty keeps, under the criteria ranking (the four one-at-a-time runs
averaged), under the pooled ranking (all sixteen runs averaged) and, on
average, when drawn at random. A range covers the ways ties at a cut-off
can fall.}\tabularnewline
\toprule\noalign{}
Of the committee's & Criteria ranking & Pooled ranking & At random \\
\midrule\noalign{}
\endfirsthead
\toprule\noalign{}
Of the committee's & Criteria ranking & Pooled ranking & At random \\
\midrule\noalign{}
\endhead
\bottomrule\noalign{}
\endlastfoot
top five & 4 & 5 & 2.9 \\
top seven, sent on to due diligence & 5 or 6 & 6 or 7 & 4.0 \\
top ten & 7 or 8 & 8 or 9 & 5.7 \\
top twenty & 13 to 15 & 15 or 16 & 11.4 \\
\end{longtable}

The pitches the filter holds back are the experts' saving. Fifteen
pitches stop at the filter, so the committee reads twenty instead of
thirty-five. The filter's two kinds of error do not cost the same. A
pitch that it lets through and the committee ranks low costs the experts
some reading and nothing more, because the committee still judges it. A
pitch that it holds back and the committee would have ranked high never
reaches the committee. At this cut-off those are one or two of the
committee's top seven under the criteria ranking, and none or one under
the pooled ranking. The cut-off is the fund's to set: a deeper cut
spares more reading and holds back more of the pitches the committee
wanted.

The fund then ran the filter in production. Its production code carries
the page, word for word, as the LLM's instructions. It calls Claude 3.7
Sonnet, one of the two models of the test, and applies the four criteria
one at a time, as the one-at-a-time setup does. Instead of a cut-off in
the ranking, production uses a pass mark: the minimum score at which the
pipeline sends a pitch on to the experts, set at 3.25. The production
record holds the LLM's evaluations of 110 pitches, all made on one day
in July 2025. Of these, 59 reached the pass mark and 51 did not (Figure
4).

\begin{figure}
\centering
\includegraphics[width=1\linewidth,height=\textheight,keepaspectratio,alt={The filter in the fund's production: the LLM's scores for 110 pitches, with the pass mark of 3.25 between the pitches held back (grey) and the pitches that passed (blue).}]{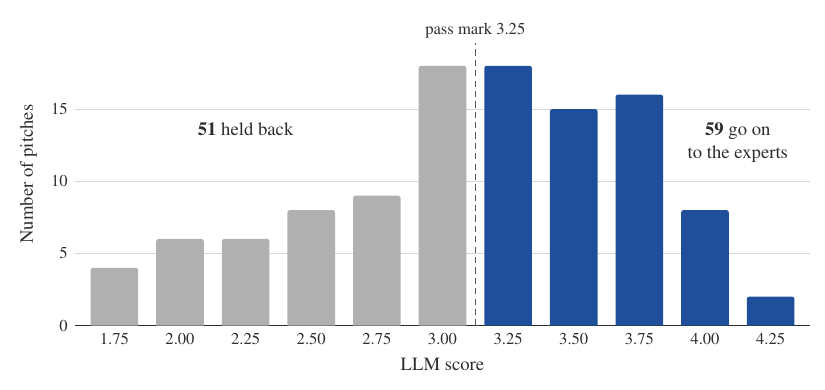}
\caption{The filter in the fund's production: the LLM's scores for 110
pitches, with the pass mark of 3.25 between the pitches held back (grey)
and the pitches that passed (blue).}
\end{figure}

The 51 pitches held back are 46\% of what the filter read, and the
fifteen held back at the study's cut-off are 43\%: the pass mark and the
cut-off each hold back a little under half of the pitches. If the
experts read only what passes, they read 59 pitches instead of 110, so
the same reading covers 110/59, or 1.86, times as many pitches. That is
the sense in which the same experts can cover almost twice as many
startups.

Running the filter costs next to nothing beside the reading it saves. To
score a pitch, the LLM is called four times, once per criterion, on a
transcript of about 190 words. The production pipeline, which also
writes a report and an email for the founder, took a little over two
minutes for a typical pitch; no price was recorded. We priced the four
scoring calls on a current model of the same class as the one in the
fund's code. At list prices of November 2026 they come to about three
cents a pitch, against the ten or more expert reviews that each pitch
reaching the committee receives. The filter also scales: an LLM can read
any number of pitches, and the experts' hours go only to the pitches it
lets through.

\section{8. Discussion}\label{discussion}

What worked here tells a committee how to run the filter: one criterion
at a time, with several runs averaged and a pass mark set for the model
that runs it. Where the filter ranks a pitch below the committee, the
pitch leaves out specifics that the experts supply from what they know.
A founder can close that gap, which is also why the human stages stay
behind the filter. And because the filter's instructions are a written
page, the fund can read them, check a judgment against them and show a
founder what was missing.

Handing an LLM the whole page is not enough. With the page in hand but
asked for one overall score, the LLMs ranked no better than with the
scale alone. Asked one criterion at a time, as the fund's production
asks, they came closest to the committee at the top of the list, and
their scores were fine enough to draw a line through. A filter has to
cut the list somewhere; a score that half of the pitches share leaves no
place to cut. Averaging several runs of that setup helps further: in
three setups of four, this one among them, the averaged runs came closer
to the committee than any single run (Section 6).

The pass mark comes last, and it belongs to the model it was set for.
Under the same page and the same setup, GPT-4.5 scored the pitches about
half a point higher than Claude (3.6 against 3.1 on average), so the
same mark would hold back a different share of pitches under each. A
ranking survives such a shift, but a pass mark does not. A fund that
changes its model sets the mark again, after checking the new model as
in Section 5.

The LLM's own reasoning shows where the filter parts ways with the
committee. We read the reasoning that the one-at-a-time setup returns
under each criterion, for pitches that the committee had ranked high and
the LLMs low. Four gaps kept turning up, one under each criterion: a
team's background asserted without specifics; traction described as
``interest'' or ``discussions'' without figures; a solution with no
account of how it works or how it differs from others; and a large
market claimed without a figure, competitors or a route to it. Our
reading, for which we kept no counts, is that the LLM scores what a
pitch states, while the experts fill such gaps from what they know of
the sector.

A founder can add those specifics. A founder can also add specifics that
the company does not have. An LLM that reads a transcript credits
nothing the pitch leaves unsaid and cannot tell whether what it says is
true, and LLM judges can be swayed by the form of a text, by padding for
instance \citep{zheng2023judging}. That is the filter's own way of being
fallible, and it is why the filter decides only which pitches are read
next. A pitch written to please it still has to get past the committee,
whose experts know the sector, and then past due diligence.

The page lets the fund read what the LLM was told: it is the text the
fund issued as its guidelines for founders and reviewers, and the fund
can change it. It also lets the fund check the LLM's judgment of a pitch
one criterion at a time. Every evaluation in the production record comes
in four parts, one per criterion. Each part carries a score, the LLM's
confidence in it, its reasoning and its suggestions for the founder, so
an expert who doubts a result can find the criterion on which they
disagree. And the page lets the fund tell a founder what was missing:
for every pitch, the production pipeline writes a report built on the
page, and an email that, for a pitch below the pass mark, says what to
improve.

\section{9. Limitations and future
work}\label{limitations-and-future-work}

Three limits bound the evidence, and each points to the study that would
lift it.

First, the evidence comes from one fund and thirty-five pitches, and the
LLMs ranked the same pitches whose reviews the page was distilled from.
The next study should distill from one set of reviews and rank another,
as \citet{yoshida2026feedback} do when they test their recovered rubrics on
held-out documents, and it should do so at another committee.

Second, alignment with the committee is not accuracy about the startups.
We have no outcomes for these companies, so we cannot say whether the
committee ranked them well, or which side was right where the LLMs and
the committee disagreed. Agreement with experts and eventual success can
differ \citep{doshi2025generative}; only following the startups will tell.

Third, the saving is counted in pitches held back, not measured in
hours. No expert's time was recorded, and the production record ends at
the pass mark: it shows which pitches passed, not what the experts then
read or how they would have judged the pitches held back. A fund that
runs the filter can record both the hours and what its experts read.

\section{10. Conclusion}\label{conclusion}

A committee's implicit judgment can be distilled cheaply from the
reviews it has already written and seated in front of the committee as a
first-pass filter. At one venture fund, the reviews of thirty-five
pitches came down to one page of four criteria and a rating scale. In
production, an LLM instructed with that page held back nearly half of
the pitches it read, so the experts, reading only what it passes, can
cover almost twice as many startups, for a few cents a pitch. Everything
the LLM was told about how the committee judges came out of the
distillation: the scale, with which alone the LLMs already ranked the
pitches in line with the committee, and the criteria, which, applied one
at a time, gave them their lead at the top of the list. A committee
therefore does not have to write a rubric before an LLM can read for it.
The reviews it has already filed are enough to instruct one.

A committee that keeps its reviews can do the same. It distills a page
from its past reviews and runs the filter as it worked here (Section 8).
Before relying on the filter, it checks it on cases it has already
judged: it lets the LLM rank them and sets that ranking beside its own
and beside a random order, most of all at the top of the list.

We expect the method to carry over to other committees that judge
without a usable rubric and keep their reviews, among them grant panels,
hiring committees and program committees. We have not shown that it
does. The check is the same for any of them, on cases the committee has
already judged, and it is how such a committee would find out.

\bibliographystyle{plainnat}
\bibliography{references}

@misc{arbuzov2026decision,
  author        = {Arbuzov, M. L.},
  year          = {2026},
  title         = {{Decision System Engineering}: Managing Bias and Noise},
  eprint        = {2611.40004},
  howpublished  = {arXiv:2611.40004},
  archivePrefix = {arXiv},
  url           = {https://arxiv.org/abs/2611.40004}
}

@misc{arbuzov2026iclr,
  author        = {Arbuzov, M. L. and Bei, S. and Mosbacker, L.},
  year          = {2026},
  title         = {An {ICLR} Acceptance Says Less Than It Used To},
  eprint        = {2611.40199},
  howpublished  = {arXiv:2611.40199},
  archivePrefix = {arXiv},
  url           = {https://arxiv.org/abs/2611.40199}
}

@misc{arbuzov2026funnel,
  author        = {Arbuzov, M. L. and Mosbacker, L. and Bei, S.},
  year          = {2026},
  title         = {Change the Funnel, Not Who May Submit: Engineering Peer Review for the Flood},
  eprint        = {2611.01076},
  howpublished  = {arXiv:2611.01076},
  archivePrefix = {arXiv},
  url           = {https://arxiv.org/abs/2611.01076}
}

@article{clark2008impact,
  author  = {Clark, C.},
  year    = {2008},
  title   = {The Impact of Entrepreneurs' Oral 'Pitch' Presentation Skills on Business Angels' Initial Screening Investment Decisions},
  journal = {Venture Capital},
  volume  = {10},
  number  = {3},
  pages   = {257--279},
  doi     = {10.1080/13691060802151945}
}

@article{csaszar2024artificial,
  author  = {Csaszar, F. A. and Ketkar, H. and Kim, H.},
  year    = {2024},
  title   = {Artificial Intelligence and Strategic Decision-Making: Evidence from Entrepreneurs and Investors},
  journal = {Strategy Science},
  volume  = {9},
  number  = {4},
  pages   = {322--345},
  doi     = {10.1287/stsc.2024.0190}
}

@article{dawes1979robust,
  author  = {Dawes, R. M.},
  year    = {1979},
  title   = {The Robust Beauty of Improper Linear Models in Decision Making},
  journal = {American Psychologist},
  volume  = {34},
  number  = {7},
  pages   = {571--582},
  doi     = {10.1037/0003-066X.34.7.571}
}

@article{doshi2025generative,
  author  = {Doshi, A. R. and Bell, J. J. and Mirzayev, E. and Vanneste, B. S.},
  year    = {2025},
  title   = {Generative Artificial Intelligence and Evaluating Strategic Decisions},
  journal = {Strategic Management Journal},
  volume  = {46},
  number  = {3},
  pages   = {583--610},
  doi     = {10.1002/smj.3677}
}

@misc{katcharovski2025predicting,
  author        = {Katcharovski, Y. and Maxwell, A. L.},
  year          = {2025},
  title         = {Predicting Business Angel Early-Stage Decision Making Using {AI}},
  eprint        = {2507.03721},
  howpublished  = {arXiv:2507.03721},
  archiveprefix = {arXiv},
  url           = {https://arxiv.org/abs/2507.03721}
}

@inproceedings{liu2023geval,
  author    = {Liu, Y. and Iter, D. and Xu, Y. and Wang, S. and Xu, R. and Zhu, C.},
  year      = {2023},
  title     = {{G-Eval}: {NLG} Evaluation Using {GPT-4} with Better Human Alignment},
  booktitle = {Proceedings of the 2023 Conference on Empirical Methods in Natural Language Processing},
  pages     = {2511--2522},
  doi       = {10.18653/v1/2023.emnlp-main.153}
}

@inproceedings{liu2024calibrating,
  author    = {Liu, Y. and Yang, T. and Huang, S. and Zhang, Z. and Huang, H. and Wei, F. and Deng, W. and Sun, F. and Zhang, Q.},
  year      = {2024},
  title     = {Calibrating {LLM}-Based Evaluator},
  booktitle = {Proceedings of the 2024 Joint International Conference on Computational Linguistics, Language Resources and Evaluation ({LREC-COLING} 2024)},
  pages     = {2638--2656},
  url       = {https://aclanthology.org/2024.lrec-main.237/}
}

@misc{sun2023instruction,
  author        = {Sun, W. and Chen, Z. and Ma, X. and Yan, L. and Wang, S. and Ren, P. and Chen, Z. and Yin, D. and Ren, Z.},
  year          = {2023},
  title         = {Instruction Distillation Makes Large Language Models Efficient Zero-Shot Rankers},
  eprint        = {2311.01555},
  howpublished  = {arXiv:2311.01555},
  archiveprefix = {arXiv},
  url           = {https://arxiv.org/abs/2311.01555}
}

@inproceedings{yoshida2026feedback,
  author    = {Yoshida, K. and Kuroki, S. and Imajuku, Y. and Iwai, R. and Goda, H. and Akiba, T.},
  year      = {2026},
  title     = {Feedback-to-Rubrics: Can We Extract Expert Criteria from Inline Comments?},
  booktitle = {{ICML} 2026 Workshop on Human-{AI} Co-Creativity},
  address   = {Seoul},
  url       = {https://openreview.net/forum?id=kBKLU3qzgW}
}

@inproceedings{zheng2023judging,
  author    = {Zheng, L. and Chiang, W.-L. and Sheng, Y. and Zhuang, S. and Wu, Z. and Zhuang, Y. and Lin, Z. and Li, Z. and Li, D. and Xing, E. P. and Zhang, H. and Gonzalez, J. E. and Stoica, I.},
  year      = {2023},
  title     = {Judging {LLM}-as-a-Judge with {MT-Bench} and {Chatbot Arena}},
  booktitle = {Advances in Neural Information Processing Systems 36 ({NeurIPS} 2023), Datasets and Benchmarks Track}
}

\end{document}